\RequirePackage{fix-cm}
\documentclass[10pt,twocolumn,letterpaper]{article}
\usepackage[pagenumbers]{cvpr}  

\input{preamble}

\definecolor{cvprblue}{rgb}{0.21,0.49,0.74}
\usepackage[pagebackref,breaklinks,colorlinks,allcolors=cvprblue]{hyperref}

\def\confName{CVPR}
\def\confYear{2027}

\title{AgriVFMBench: Are Vision Foundation Models Ready \\ for Agricultural Robots in the Field?}

\author{Vasileios Tzouras \qquad Paraskevas Pegios \qquad Lazaros Nalpantidis\\[5pt]
Technical University of Denmark (DTU) \qquad Pioneer Centre for Artificial Intelligence\\
{\tt\small \{vatzo, ppar, lanalpa\}@dtu.dk}
}

\usepackage[protrusion=true,expansion=true]{microtype}
\AtBeginDocument{%
    \tolerance=2000
    \emergencystretch=0pt
    \setlength{\parfillskip}{0pt plus 0.25\columnwidth}%
}

\begin{document}
\maketitle
\newlength{\shiftht}\setlength{\shiftht}{\maxdimen}%

\begin{abstract}
Agricultural robots need perception that works in the field, runs onboard with limited compute and energy, and learns from few labels. General-purpose vision foundation models (VFMs) transfer well, and agricultural VFMs have recently emerged, but each is evaluated under its own protocol and rarely on embedded hardware. We introduce AgriVFMBench, an open benchmark of five in-field tasks on nine datasets from ground robots, unmanned aerial vehicles (UAVs), and handheld and fixed cameras. We evaluate 17 backbones spanning general-purpose VFMs, agricultural VFMs, and ImageNet-pretrained models under a common protocol that addresses the perception and deployment requirements of agricultural robots. Our results show that general-purpose VFMs remain strong candidates for agricultural perception, although their suitability depends on the task and deployment constraints. Compact models such as ConvNeXt-T offer a favourable accuracy–efficiency trade-off for onboard deployment. Based on our findings, we provide practical guidelines for backbone selection and identify directions for future agricultural VFMs development. We release the benchmark for future research on agricultural VFMs at \url{https://dtu-pas.github.io/agrivfmbench}.
\end{abstract}

\section{Introduction}\label{sec:intro}
Agricultural robots rely on crop and weed perception for weeding, targeted treatment, and crop monitoring~\cite{ahmadi2022bonnbot}. This involves recognising species, segmenting and detecting plants, and estimating their 3D structure. On ground robots and unmanned aerial vehicles (UAVs), these tasks run onboard with limited compute and energy~\cite{agrijetsonbench}. Labelled field data are also scarce due to annotation costs, with most datasets containing only a few hundred to a few thousand images~\cite{cawl,horseradish,weedfrance}. Robot vision models are thus often pretrained on large generic datasets and fine-tuned on field data~\cite{hasan2021weeds}. Vision foundation models (VFMs)~\cite{dinov3}, trained on diverse web-scale data, transfer well to new tasks with little labelled data~\cite{bommasani2021}, including weed detection and disease identification~\cite{espejo2025}.

However, existing agricultural foundation models mostly target plant phenotyping or species recognition~\cite{fomo4wheat,sprout,leafvision,moummad2026} rather than the perception tasks of field robots, such as weed detection and crop segmentation in field images. These models are evaluated under different protocols and rarely report inference speed or energy on embedded hardware. Recent examples include FoMo4Wheat~\cite{fomo4wheat}, SPROUT~\cite{sprout}, LeafVision~\cite{leafvision}, and PlantSSL~\cite{moummad2026}, while AgriMAE~\cite{agrimae} adapts an ImageNet-pretrained model to in-field images. These models differ in pretraining data, scale, objective, and architecture~\cite{sprout}, making it hard to disentangle what drives their performance.
Whether general-purpose or agricultural VFMs are better suited to field robots remains an open question. Existing evaluations rarely assess label efficiency, robustness, generalisation, and onboard inference together.

\begin{figure}[!t]
    \centering
    \includegraphics[width=0.945\columnwidth]{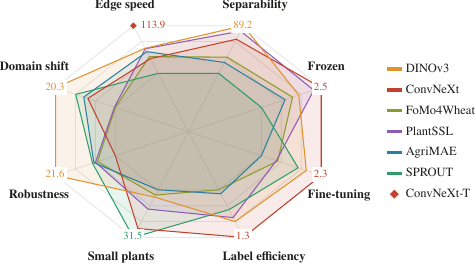}
    \caption{\textbf{AgriVFMBench.} General-purpose and agricultural VFMs on eight axes aggregated from our experiments, from worst (inside) to best (outside). Numbers: best model. Frozen, fine-tuning, and label efficiency (1\% labels): average rank over datasets. Separability: mean $k$-nearest neighbour ($k$NN) accuracy over three datasets. Small plants and robustness: average precision on CropAndWeed. Domain shift: average precision on held-out RumexWeeds sets. Edge speed: mean frames per second (FPS) with real-time heads on an NVIDIA Jetson Orin Nano.}
    \label{fig:hero}
\end{figure}

\begin{figure*}[t]
    \centering
    \input{figs/benchmark}
    \caption{\textbf{AgriVFMBench overview.} \emph{Top}: Datasets, tasks, metrics, acquisition platform, capture system, country, and train\,/\,validation\,/\,test splits. Ground-level images are captured about 1\,m above the plants (RumexWeeds at an oblique viewing angle of 75$^\circ$), UAV images from 10\,m (USU Corn) and 21\,m (PhenoBench). \emph{Bottom}: Comparison with agricultural vision studies. Tasks: classification (C), semantic (S) and instance segmentation (I), object detection (D), and depth estimation (Z). Platforms: ground robot, UAV, handheld, and fixed camera. FT: full fine-tuning. LE: label efficiency. Domain shift: new fields, seasons, or platforms.}
    \label{fig:benchmark}
\end{figure*}

To address this, we introduce \textbf{AgriVFMBench}, an open benchmark of VFMs for in-field agricultural tasks (Fig.~\ref{fig:hero}). We cover five tasks relevant to agricultural robots: classification for species identification, semantic segmentation for targeted spraying, instance segmentation for leaf-level analysis, object detection for plant localisation, and depth estimation for 3D perception. To reflect field conditions and onboard constraints, we select nine public datasets spanning six countries and nine crops, captured by ground robots, UAVs, and handheld and fixed cameras, and measure inference speed and energy on an embedded graphics processing unit (GPU) commonly used on such platforms (Fig.~\ref{fig:benchmark}).

We compare four general-purpose VFMs~\cite{dinov3,siglip2,sam}, five agricultural~\cite{sprout,leafvision,fomo4wheat,agrimae,moummad2026}, and four ImageNet-pretrained models~\cite{vit,lejepa,mae,mobilenetv4} (17 backbones including size variants). Each is evaluated frozen and fine-tuned along with feature analysis, with selected models tested for label efficiency, robustness, generalisation, and embedded inference with real-time heads. As shown in Fig.~\ref{fig:hero}, general-purpose VFMs remain competitive with agricultural ones. However, frozen and fine-tuned rankings differ, accuracy does not always imply robustness, and SPROUT and ConvNeXt, which process images convolutionally, lead on small plants. We also explore parameter-efficient and data-efficient continual pretraining on field data~\cite{agrimae}: AgriMAE improves on the masked autoencoder (MAE), while adaptation brings limited gains to DINOv3. On an NVIDIA Jetson Orin Nano, ConvNeXt-T stays close to larger models at over 40 frames per second (FPS). Our main contributions are the following:
\begin{itemize}
    \item A unified framework for evaluating VFMs across diverse in-field agricultural tasks and platforms, from ground robots and UAVs to handheld and fixed cameras.
    \item A comprehensive evaluation of 17 backbones, covering feature representations, label efficiency, robustness, domain shift, architecture, and continual pretraining.
    \item An embedded evaluation showing that compact general-purpose VFMs can compete with larger and agricultural models at higher speeds and lower energy per frame.
    \item Practical guidelines for backbone selection in agricultural robots and directions for future agricultural VFMs development, derived from the benchmark results.
\end{itemize}

\section{Related Work}\label{sec:related}
\noindent\textbf{Agricultural VFMs.} Early agricultural backbones used contrastive and noise-discrimination objectives~\cite{guldenring2021,hindel2023inod,sornapudi2024}. Recent foundation models pretrain on millions of images, either of a single crop as in FoMo4Wheat~\cite{fomo4wheat}, or of many crops as in SPROUT~\cite{sprout} and A100~\cite{a100}. PlantSSL~\cite{moummad2026}, WeedNet~\cite{weednet}, and LeafVision~\cite{leafvision} learn from citizen-science and leaf images. Prior work targets phenotyping~\cite{fomo4wheat,sprout}, disease recognition~\cite{a100,leafvision,moummad2026}, or herbicide trials~\cite{benito2025}, and several lack public weights~\cite{sornapudi2024,benito2025,a100,agrifmplus,weednet,deng2026yolo}. Another line of work adapts general-purpose models to field images~\cite{benito2025,deng2026yolo}, as in Agri-FM+~\cite{agrifmplus} and AgriMAE~\cite{agrimae}. We evaluate the five agricultural VFMs with public weights against general-purpose ones on in-field robot tasks and explore efficient continual pretraining of DINOv3. \\

\begin{table*}[t]
    \centering
    \caption{Main results. Rank: mean rank over the datasets. SAM: segmentation only. $^\dagger$In the model's pretraining data, not ranked.}
    \label{tab:main}
    \scriptsize
    \setlength{\tabcolsep}{3pt}\renewcommand{\arraystretch}{1.1}%
    \sbox0{\let\sdpm\pm\renewcommand{\pm}{\color{black!45}\sdpm}%
\setlength{\aboverulesep}{0pt}\setlength{\belowrulesep}{0pt}%
\begin{tabular}{clll||cccccccc||c}
        \toprule
     & & & &  {Accuracy \,$\uparrow$}~\taskC & \multicolumn{2}{c}{ { mIoU\,$\uparrow$}~\taskS} & \multicolumn{3}{c}{ {mAP\textsubscript{\fontsize{4pt}{4pt}\selectfont 50:95}\,$\uparrow$}~\taskD} &  { Mask mAP\textsubscript{\fontsize{4pt}{4pt}\selectfont 50:95}\,$\uparrow$}~\taskI & {RMSE (mm) \,$\downarrow$}~\taskZ  & Rank \,$\downarrow$  \\
        \cmidrule(lr){5-5}\cmidrule(lr){6-7}\cmidrule(lr){8-10}\cmidrule(lr){11-11}\cmidrule(lr){12-12}
 & \textbf{Model} & \textbf{Architecture} & \textbf{Pre-training Data} & {\color{pGnd}\icground}\,\textbf{DeepWeeds} & {\color{pUav}\icuav}\,\textbf{PhenoBench} & {\color{pRob}\icrobot}\,\textbf{WeedFrance} & {\color{pHand}\ichand}\,\textbf{CropAndWeed} & {\color{pHand}\ichand}\kern1pt{\color{pRob}\icrobot}\,\textbf{Horseradish} & {\color{pUav}\icuav}\,\textbf{USU Corn} & {\color{pHand}\ichand}\,\textbf{CAWL} & {\color{pRob}\icrobot}\,\textbf{Sugar Beets} &  (Count) \\
        \midrule
\rowcolor{fnd!10}\cellcolor{white} & DINOv3~\cite{dinov3}\,{\tiny\color{black!50}TMLR~'26} & ViT-B/16 {\tiny\color{black!50}(85.7\,M)} & LVD {\tiny\color{black!50}(1.7\,B)} & 94.91$_{\pm0.18}$ & 78.20$_{\pm0.31}$ & 81.46$_{\pm0.35}$ & 31.90$_{\pm0.16}$ & 73.08$_{\pm0.86}$ & 33.20$_{\pm1.65}$ & \textbf{50.72$_{\pm1.13}$} & 16.78$_{\pm0.12}$ & 4.3\,{\color{black!45}(8)} \\
\rowcolor{fnd!10}\cellcolor{white} & ConvNeXt~\cite{dinov3}\,{\tiny\color{black!50}TMLR~'26} & ConvNeXt-B {\tiny\color{black!50}(87.6\,M)} & LVD {\tiny\color{black!50}(1.7\,B)} & 93.27$_{\pm0.15}$ & \textbf{82.79$_{\pm0.69}$} & \textbf{82.95$_{\pm0.29}$} & 39.67$_{\pm0.09}$ & 73.91$_{\pm0.19}$ & 35.28$_{\pm0.58}$ & 47.55$_{\pm0.70}$ & \textbf{16.44$_{\pm0.08}$} & \textbf{2.5}\,{\color{black!45}(8)} \\
\rowcolor{fnd!10}\cellcolor{white} & SigLIP 2~\cite{siglip2}\,{\tiny\color{black!50}arXiv~'25} & ViT-B/16 {\tiny\color{black!50}(85.8\,M)} & WebLI {\tiny\color{black!50}(10\,B)} & 90.20$_{\pm0.53}$ & 73.99$_{\pm1.00}$ & 79.17$_{\pm0.56}$ & 24.62$_{\pm0.06}$ & 66.63$_{\pm0.06}$ & 21.75$_{\pm0.29}$ & 30.20$_{\pm0.39}$ & 17.35$_{\pm0.07}$ & 9.8\,{\color{black!45}(8)} \\
\rowcolor{fnd!10}\cellcolor{white} & SAM~\cite{sam}\,{\tiny\color{black!50}ICCV~'23} & ViT-B/16 {\tiny\color{black!50}(89.7\,M)} & SA-1B {\tiny\color{black!50}(11\,M)} & -- & 78.05$_{\pm0.26}$ & 80.86$_{\pm0.37}$ & -- & -- & -- & 37.92$_{\pm0.85}$ & -- & -- \\
\rowcolor{inet!10}\cellcolor{white} & Supervised ViT~\cite{vit}\,{\tiny\color{black!50}ICLR~'21} & ViT-B/16 {\tiny\color{black!50}(85.8\,M)} & ImageNet-21k {\tiny\color{black!50}(14\,M)} & 92.82$_{\pm0.43}$ & 75.56$_{\pm0.12}$ & 79.86$_{\pm0.39}$ & 23.82$_{\pm0.03}$ & 68.03$_{\pm0.20}$ & 27.21$_{\pm0.88}$ & 28.26$_{\pm0.56}$ & 16.96$_{\pm0.10}$ & 8.1\,{\color{black!45}(8)} \\
\rowcolor{inet!10}\cellcolor{white} & LeJEPA~\cite{lejepa}\,{\tiny\color{black!50}arXiv~'25} & ViT-B/16 {\tiny\color{black!50}(85.8\,M)} & ImageNet-1k {\tiny\color{black!50}(1.3\,M)} & 91.40$_{\pm0.29}$ & 77.44$_{\pm0.21}$ & 80.60$_{\pm0.30}$ & 31.94$_{\pm0.18}$ & 72.90$_{\pm0.75}$ & 32.21$_{\pm0.16}$ & 34.83$_{\pm1.11}$ & 16.60$_{\pm0.10}$ & 5.8\,{\color{black!45}(8)} \\
\rowcolor{inet!10}\cellcolor{white} & MAE~\cite{mae}\,{\tiny\color{black!50}CVPR~'22} & ViT-B/16 {\tiny\color{black!50}(85.8\,M)} & ImageNet-1k {\tiny\color{black!50}(1.3\,M)} & 85.26$_{\pm0.38}$ & 74.83$_{\pm2.14}$ & 80.38$_{\pm0.36}$ & 35.64$_{\pm0.16}$ & 74.24$_{\pm0.21}$ & 36.27$_{\pm0.49}$ & 25.90$_{\pm0.94}$ & 17.24$_{\pm0.07}$ & 6.9\,{\color{black!45}(8)} \\
\rowcolor{agr!10}\cellcolor{white} & FoMo4Wheat~\cite{fomo4wheat}\,{\tiny\color{black!50}arXiv~'25} & ViT-B/14 {\tiny\color{black!50}(86.6\,M)} & Wheat {\tiny\color{black!50}(2.5\,M)} & 90.96$_{\pm0.20}$ & 78.11$_{\pm0.08}$ & 81.56$_{\pm0.11}$ & 32.81$_{\pm0.01}$ & 73.51$_{\pm0.35}$ & 34.84$_{\pm0.75}$ & 33.92$_{\pm0.54}$ & 16.63$_{\pm0.15}$ & 4.8\,{\color{black!45}(8)} \\
\rowcolor{agr!10}\cellcolor{white} & LeafVision~\cite{leafvision}\,{\tiny\color{black!50}EAAI~'26} & ViT-B/16 {\tiny\color{black!50}(85.8\,M)} & Leaves {\tiny\color{black!50}(540\,K)} & 94.24$_{\pm0.32}$$^\dagger$ & 76.09$_{\pm0.00}$ & 79.76$_{\pm0.24}$ & 29.56$_{\pm0.17}$ & 74.40$_{\pm0.26}$ & 32.67$_{\pm0.37}$ & 32.06$_{\pm1.06}$ & 17.06$_{\pm0.10}$ & 7.0\,{\color{black!45}(7)} \\
\rowcolor{agr!10}\cellcolor{white} & PlantSSL~\cite{moummad2026}\,{\tiny\color{black!50}ICPRW~'26} & ViT-B/16 {\tiny\color{black!50}(85.8\,M)} & iNat {\tiny\color{black!50}(1.1\,M)} & \textbf{97.08$_{\pm0.15}$} & 78.15$_{\pm0.08}$ & 81.43$_{\pm0.37}$ & \textbf{41.17$_{\pm0.11}$} & 74.31$_{\pm0.51}$ & 35.26$_{\pm0.51}$ & 43.43$_{\pm0.85}$ & 16.89$_{\pm0.04}$ & 3.1\,{\color{black!45}(8)} \\
\rowcolor{agr!10}\cellcolor{white} & AgriMAE~\cite{agrimae}\,{\tiny\color{black!50}ECCVW~'26} & ViT-B/16 {\tiny\color{black!50}(95.3\,M)} & AgriField {\tiny\color{black!50}(40\,K)} & 87.80$_{\pm0.74}$ & 77.20$_{\pm0.14}$$^\dagger$ & 80.68$_{\pm0.12}$ & 36.73$_{\pm0.21}$ & 74.06$_{\pm0.61}$ & \textbf{37.34$_{\pm1.17}$} & 26.31$_{\pm0.87}$ & 17.06$_{\pm0.10}$ & 5.4\,{\color{black!45}(7)} \\
\rowcolor{agr!10}\cellcolor{white}\multirow{-12}{*}{\rotatebox{90}{\textsc{Frozen}}} & SPROUT~\cite{sprout}\,{\tiny\color{black!50}ECCVW~'26} & DiT-B/16 {\tiny\color{black!50}(51.7\,M)} & Crops {\tiny\color{black!50}(2.6\,M)} & 81.26$_{\pm0.89}$ & 76.06$_{\pm0.11}$ & 79.86$_{\pm0.41}$ & 30.45$_{\pm0.18}$ & \textbf{74.72$_{\pm0.61}$} & 35.90$_{\pm0.36}$ & 25.33$_{\pm1.14}$ & 17.08$_{\pm0.04}$ & 7.3\,{\color{black!45}(8)} \\
    \midrule
\rowcolor{fnd!10}\cellcolor{white} & DINOv3~\cite{dinov3}\,{\tiny\color{black!50}TMLR~'26} & ViT-B/16 {\tiny\color{black!50}(85.7\,M)} & LVD {\tiny\color{black!50}(1.7\,B)} & 98.31$_{\pm0.41}$ & 82.64$_{\pm0.12}$ & 82.69$_{\pm0.08}$ & 47.84$_{\pm0.09}$ & 79.08$_{\pm0.56}$ & 37.05$_{\pm0.37}$ & \textbf{50.88$_{\pm0.61}$} & 16.06$_{\pm0.02}$ & 3.4\,{\color{black!45}(8)} \\
\rowcolor{fnd!10}\cellcolor{white} & ConvNeXt~\cite{dinov3}\,{\tiny\color{black!50}TMLR~'26} & ConvNeXt-B {\tiny\color{black!50}(87.6\,M)} & LVD {\tiny\color{black!50}(1.7\,B)} & 97.24$_{\pm0.48}$ & \textbf{84.74$_{\pm0.64}$} & \textbf{83.60$_{\pm0.38}$} & 51.23$_{\pm0.07}$ & \textbf{81.08$_{\pm0.47}$} & 40.65$_{\pm1.35}$ & 49.92$_{\pm0.65}$ & \textbf{13.80$_{\pm0.01}$} & \textbf{2.3}\,{\color{black!45}(8)} \\
\rowcolor{fnd!10}\cellcolor{white} & SigLIP 2~\cite{siglip2}\,{\tiny\color{black!50}arXiv~'25} & ViT-B/16 {\tiny\color{black!50}(85.8\,M)} & WebLI {\tiny\color{black!50}(10\,B)} & 97.69$_{\pm0.11}$ & 79.77$_{\pm0.16}$ & 81.58$_{\pm0.17}$ & 44.13$_{\pm0.10}$ & 78.59$_{\pm0.35}$ & 31.93$_{\pm0.51}$ & 42.12$_{\pm1.42}$ & 16.37$_{\pm0.01}$ & 7.4\,{\color{black!45}(8)} \\
\rowcolor{fnd!10}\cellcolor{white} & SAM~\cite{sam}\,{\tiny\color{black!50}ICCV~'23} & ViT-B/16 {\tiny\color{black!50}(89.7\,M)} & SA-1B {\tiny\color{black!50}(11\,M)} & -- & 81.06$_{\pm0.20}$ & 82.34$_{\pm0.42}$ & -- & -- & -- & 45.04$_{\pm1.27}$ & -- & -- \\
\rowcolor{inet!10}\cellcolor{white} & Supervised ViT~\cite{vit}\,{\tiny\color{black!50}ICLR~'21} & ViT-B/16 {\tiny\color{black!50}(85.8\,M)} & ImageNet-21k {\tiny\color{black!50}(14\,M)} & 98.14$_{\pm0.17}$ & 79.92$_{\pm0.07}$ & 81.60$_{\pm0.39}$ & 43.86$_{\pm0.23}$ & 78.70$_{\pm0.75}$ & 33.61$_{\pm0.17}$ & 43.59$_{\pm1.44}$ & 16.27$_{\pm0.05}$ & 6.4\,{\color{black!45}(8)} \\
\rowcolor{inet!10}\cellcolor{white} & LeJEPA~\cite{lejepa}\,{\tiny\color{black!50}arXiv~'25} & ViT-B/16 {\tiny\color{black!50}(85.8\,M)} & ImageNet-1k {\tiny\color{black!50}(1.3\,M)} & 97.39$_{\pm0.27}$ & 81.31$_{\pm0.03}$ & 82.98$_{\pm0.09}$ & 43.52$_{\pm0.09}$ & 77.85$_{\pm0.54}$ & 33.11$_{\pm0.69}$ & 39.06$_{\pm0.51}$ & 16.25$_{\pm0.05}$ & 7.0\,{\color{black!45}(8)} \\
\rowcolor{inet!10}\cellcolor{white} & MAE~\cite{mae}\,{\tiny\color{black!50}CVPR~'22} & ViT-B/16 {\tiny\color{black!50}(85.8\,M)} & ImageNet-1k {\tiny\color{black!50}(1.3\,M)} & 96.34$_{\pm0.76}$ & 81.47$_{\pm0.07}$ & 82.91$_{\pm0.07}$ & 44.58$_{\pm0.27}$ & 78.56$_{\pm0.82}$ & 35.66$_{\pm0.26}$ & 38.81$_{\pm0.70}$ & 16.57$_{\pm0.14}$ & 7.0\,{\color{black!45}(8)} \\
\rowcolor{agr!10}\cellcolor{white} & FoMo4Wheat~\cite{fomo4wheat}\,{\tiny\color{black!50}arXiv~'25} & ViT-B/14 {\tiny\color{black!50}(86.6\,M)} & Wheat {\tiny\color{black!50}(2.5\,M)} & 97.50$_{\pm0.09}$ & 81.87$_{\pm0.13}$ & 83.10$_{\pm0.06}$ & 45.95$_{\pm0.12}$ & 78.37$_{\pm1.12}$ & 35.05$_{\pm0.63}$ & 36.69$_{\pm1.54}$ & 15.91$_{\pm0.07}$ & 5.5\,{\color{black!45}(8)} \\
\rowcolor{agr!10}\cellcolor{white} & LeafVision~\cite{leafvision}\,{\tiny\color{black!50}EAAI~'26} & ViT-B/16 {\tiny\color{black!50}(85.8\,M)} & Leaves {\tiny\color{black!50}(540\,K)} & 96.83$_{\pm0.39}$$^\dagger$ & 79.16$_{\pm0.14}$ & 81.70$_{\pm0.06}$ & 41.47$_{\pm0.17}$ & 78.11$_{\pm0.97}$ & 31.81$_{\pm0.56}$ & 36.63$_{\pm0.57}$ & 16.47$_{\pm0.04}$ & 10.1\,{\color{black!45}(7)} \\
\rowcolor{agr!10}\cellcolor{white} & PlantSSL~\cite{moummad2026}\,{\tiny\color{black!50}ICPRW~'26} & ViT-B/16 {\tiny\color{black!50}(85.8\,M)} & iNat {\tiny\color{black!50}(1.1\,M)} & \textbf{98.53$_{\pm0.19}$} & 80.67$_{\pm0.07}$ & 82.80$_{\pm0.06}$ & 47.96$_{\pm0.16}$ & 78.54$_{\pm0.50}$ & 34.68$_{\pm0.79}$ & 43.88$_{\pm0.44}$ & 16.50$_{\pm0.04}$ & 5.6\,{\color{black!45}(8)} \\
\rowcolor{agr!10}\cellcolor{white} & AgriMAE~\cite{agrimae}\,{\tiny\color{black!50}ECCVW~'26} & ViT-B/16 {\tiny\color{black!50}(95.3\,M)} & AgriField {\tiny\color{black!50}(40\,K)} & 97.30$_{\pm0.30}$ & 81.36$_{\pm0.35}$$^\dagger$ & 82.86$_{\pm0.08}$ & 44.92$_{\pm0.05}$ & 78.48$_{\pm0.74}$ & 36.91$_{\pm0.84}$ & 38.40$_{\pm2.97}$ & 16.42$_{\pm0.03}$ & 6.7\,{\color{black!45}(7)} \\
\rowcolor{agr!10}\cellcolor{white}\multirow{-12}{*}{\rotatebox{90}{\textsc{Fine-tuned}}} & SPROUT~\cite{sprout}\,{\tiny\color{black!50}ECCVW~'26} & DiT-B/16 {\tiny\color{black!50}(51.7\,M)} & Crops {\tiny\color{black!50}(2.6\,M)} & 96.82$_{\pm0.24}$ & 83.33$_{\pm0.14}$ & 83.46$_{\pm0.52}$ & \textbf{52.53$_{\pm0.20}$} & 79.84$_{\pm0.19}$ & \textbf{42.11$_{\pm0.35}$} & 38.29$_{\pm1.37}$ & 16.35$_{\pm0.08}$ & 4.0\,{\color{black!45}(8)} \\
    \bottomrule
\end{tabular}
}%
    \addtolength{\tabcolsep}{\dimexpr(\textwidth*\number\dimexpr\ht0+\dp0\relax/\number\dimexpr164.55pt\relax-\wd0)/26\relax}%
    \adjustbox{max width=\textwidth, totalheight=164.55pt}{}
\end{table*}

\noindent\textbf{Computer vision benchmarks.} General benchmarks evaluate frozen features with $k$-nearest neighbours ($k$NN) and linear probing~\cite{dinov3}, adaptation with few labels~\cite{zhai2019vtab}, robustness to common corruptions~\cite{hendrycks2019}, and out-of-distribution generalisation~\cite{goldblum2023}. Others compare self-supervised and supervised pretraining on the same architectures and at similar data scale~\cite{goldblum2023}, frozen and fine-tuned VFMs across datasets and decoders~\cite{kerssies2024}, and efficiency metrics~\cite{dehghani2022}. Domain benchmarks in remote sensing~\cite{pangaea} and medical imaging~\cite{huix2024,fournel2026} test whether in-domain pretraining improves on general-purpose models, evaluating frozen and fine-tuned features across tasks. We bring these axes together for agricultural robots, comparing general-purpose and agricultural VFMs under one protocol on in-field tasks. \\

\noindent\textbf{Agricultural vision evaluations.} Existing studies compare architectures with fixed pretraining for weed classification~\cite{cottonweedid15,espejo2025} and detection~\cite{yoloweeds}, including cross-dataset transfer~\cite{zdraveska2026}. Others vary detector pretraining~\cite{schrag2026,deng2026yolo} or measure Jetson speed~\cite{mwitta2024} and energy~\cite{agrijetsonbench}. For phenotyping, supervised pretraining outperforms self-supervised pretraining~\cite{ogidi2023}, while field pretraining helps crop and weed segmentation~\cite{roggiolani2023}. Multimodal benchmarks find vision-language models perform near random on weed identification~\cite{agrobench} and misread UAV and satellite images from a ground-level bias~\cite{agroomni}, ignoring onboard cost. To the best of our knowledge, prior evaluation studies test aspects in isolation, on few datasets and tasks, and none evaluates released agricultural VFMs (Fig.~\ref{fig:benchmark}). \emph{AgriVFMBench} is thus the first \emph{holistic benchmark} of general-purpose and agricultural VFMs for field robots, spanning nine datasets and five tasks. \\

\noindent\textbf{Perception on field robots.} Field robots must detect small plants~\cite{sugarbeets}, handle changing conditions~\cite{tzouras2024}, learn from few labels~\cite{roggiolani2023}, and run in real time on low-power hardware~\cite{agrijetsonbench}. Earlier studies use task-specific models~\cite{milioto2018} or cross-field domain adaptation~\cite{tzouras2024} and generalisation~\cite{weyler2023dg}. VFMs promise features that transfer with few labels~\cite{bommasani2021}, yet are mostly evaluated on accuracy alone, leaving open whether they meet these requirements and at what onboard cost. We design AgriVFMBench to reflect field conditions and onboard constraints, testing transfer across platforms or seasons and running the models on an NVIDIA Jetson Orin Nano, an embedded GPU used on field robots~\cite{mwitta2024,agrijetsonbench}.

\section{Benchmark Design}\label{sec:design}
\noindent\textbf{Models.} We evaluate 17 backbones from 13 model families, including size variants, that differ in pretraining objective, data, and architecture (Table~\ref{tab:main}). Eight are general-purpose: the foundation models DINOv3~\cite{dinov3}, its distilled \mbox{ConvNeXt}~\cite{dinov3}, \mbox{SigLIP 2}~\cite{siglip2}, the Segment Anything Model (SAM) image encoder~\cite{sam}, the ImageNet-supervised vision transformer (ViT)~\cite{vit}, LeJEPA~\cite{lejepa}, MAE~\cite{mae}, and MobileNetV4~\cite{mobilenetv4}. Five are agricultural VFMs with public weights: FoMo4Wheat~\cite{fomo4wheat}, trained with the DINOv2 recipe, and SPROUT~\cite{sprout}, a diffusion model, pretrained on 2.5\,M wheat and 2.6\,M multi-crop field images, respectively; LeafVision~\cite{leafvision} and PlantSSL~\cite{moummad2026} use self-distillation on 540\,K leaf and 1.1\,M citizen-science plant images, respectively; and AgriMAE~\cite{agrimae} adapts MAE to 40\,K field images. The main evaluation covers 12 base (B) backbones (Table~\ref{tab:main}), with five additional variants tested for embedded inference (\mbox{DINOv3-S}, ConvNeXt-T/S, SPROUT-S, and \mbox{MobileNetV4-S}). \\

\begin{figure*}[t]
    \centering
    \includegraphics[width=\textwidth]{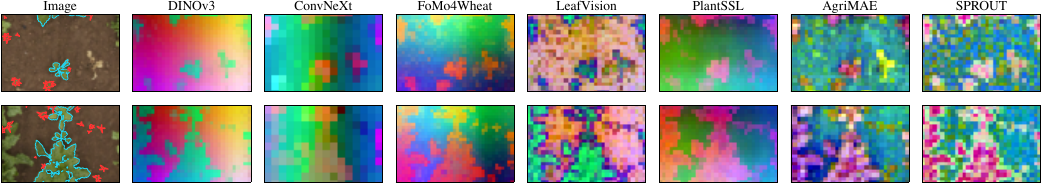}
    \caption{Frozen patch features on PhenoBench. The first three principal components in RGB. Left: crop (cyan) and weed (red) outlines.}
    \label{fig:pca}
\end{figure*}

\begin{figure}[t]
    \centering
    \includegraphics[width=\columnwidth]{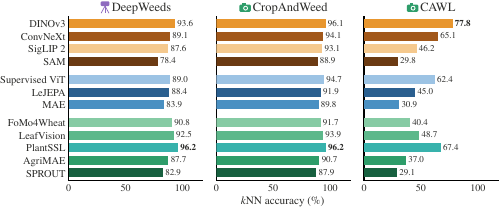}
    \caption{Weighted $k$NN accuracy on frozen features (DeepWeeds images; CropAndWeed and CAWL object crops).}
    \label{fig:knn}
\end{figure}

\noindent\textbf{Tasks and datasets.} We evaluate five tasks on nine datasets (Fig.~\ref{fig:benchmark}): classification (C), semantic (S) and instance segmentation (I), detection (D), and depth estimation (Z). We use datasets reflecting field conditions with no known overlap with agricultural pretraining data, except where marked. DeepWeeds~\cite{deepweeds} contains ground-level images of eight weed species and a negative class from Australian rangeland. PhenoBench~\cite{phenobench} (UAV, sugar beet) and WeedFrance~\cite{weedfrance} (robot, maize and bean) provide pixel-level annotations of soil, crop, and weed. For detection, CropAndWeed~\cite{cropandweed} and Horseradish~\cite{horseradish} annotate crops and weeds in handheld and robot images, respectively. The Utah State University corn weed dataset
(USU Corn)~\cite{usucorn} targets three weed species in UAV images of corn fields, while RumexWeeds~\cite{rumexweeds} targets dock plants in robot images of grasslands. CropAndWeedAndLeaf (CAWL)~\cite{cawl} provides individual leaf masks for 23 species in single-plant images from CropAndWeed, and Sugar Beets~\cite{sugarbeets} provides robot-acquired RGB and depth (RGB-D) images of sugar beet fields for depth estimation. Together, they cover six countries and nine crops and include images captured by ground robots, UAVs, and handheld and fixed cameras, and a wide range of plant sizes. PhenoBench is evaluated on its validation split, as test labels are hidden. LeafVision was pretrained on DeepWeeds. \\

\noindent\textbf{Training.} For all backbones, we use the same task heads: a linear classifier, UPerNet~\cite{upernet} for semantic segmentation, Faster and Mask R-CNN~\cite{fasterrcnn,maskrcnn} with a feature pyramid network (FPN)~\cite{fpn} for detection and instance segmentation, and the dense prediction transformer (DPT)~\cite{dpt} for depth estimation. For embedded deployment, we use the real-time SegFormer~\cite{segformer} and YOLO26~\cite{yolo26}. Transformers use the ViTDet~\cite{vitdet} simple feature pyramid, whereas convolutional neural networks (CNNs) use their four stages. We evaluate each backbone \emph{frozen} (head only) and \emph{fine-tuned} (all weights). For a fair comparison, we tune hyperparameters on validation sets and report test scores over three seeds. \\

\begin{figure}[t]
    \centering
    \includegraphics[width=\columnwidth]{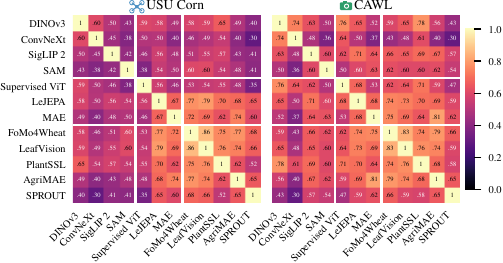}\\[4pt]
    \includegraphics[width=\columnwidth]{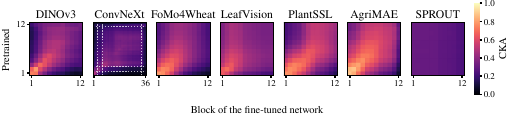}
    \caption{Centred kernel alignment (CKA): last-layer pairwise similarity on USU Corn and CAWL (top); layerwise pretrained vs. fine-tuned similarity on CropAndWeed (bottom).}
    \label{fig:cka}
\end{figure}

\noindent\textbf{Representation and adaptation.} We assess \emph{class separability} via weighted $k$-nearest neighbour ($k$NN) classification ($k\,{=}\,20$) on class tokens (mean patch tokens if absent) and visualise patch features via their first three principal components (PCA). We measure similarity using linear centred kernel alignment (CKA)~\cite{cka} between last-layer features of base variants (Table~\ref{tab:main}) and blockwise before and after fine-tuning for DINOv3, ConvNeXt, and agricultural VFMs. For \emph{label efficiency}, we use 1, 2, 5, 10, and 25\% nested training subsets of DeepWeeds, CropAndWeed, and PhenoBench. Following AgriMAE~\cite{agrimae}, we explore \emph{continual pretraining} of DINOv3 on field images. On AgriField--40K, we test two parameter-efficient methods: AdaptFormer~\cite{adaptformer}, training parallel multilayer perceptron (MLP) adapters, and ExPLoRA~\cite{explora}, training low-rank attention updates, the last block, and normalisation layers. We also test DIET-CP~\cite{dietcp}, training the last two blocks to classify 1,000 unlabelled training images per task as individual classes. \\

\noindent\textbf{Field conditions.} For \emph{small plants}, we analyse CropAnd-Weed box average precision (AP) by class and object size (in 16\,px patches) at 512 and 1024\,px input. For \emph{robustness}, we apply six \mbox{ImageNet-C} corruptions~\cite{hendrycks2019} (motion and defocus blur, brightness, contrast, Gaussian and shot noise) at five severities to CropAndWeed and PhenoBench. For \emph{domain shift}, we test PhenoBench (UAV) models on robot images of the same crop (Sugar Beets, RGB images with masks) and other crops (WeedFrance), and WeedFrance models on PhenoBench. Transfer is zero-shot; labels map to soil, crop (sugar beet, maize, and bean), and weed. On RumexWeeds, we train on a random split and on three splits holding out a farm or season. To investigate the roles of \emph{architecture} and \emph{pretraining}, we fine-tune SPROUT with its convolutional layers or transformer frozen or randomly initialised, and replace DINOv3's patch embedding with randomly initialised SPROUT convolutional layers. For \emph{deployment}, we fine-tune models with real-time heads on DeepWeeds, WeedFrance, and USU Corn, compile the models with TensorRT in 16-bit
floating-point precision (FP16), keeping ViT attention in FP32 where FP16 overflows, and run with a batch size of 1 on an NVIDIA Jetson Orin Nano at maximum power. \\

\noindent\textbf{Evaluation metrics.} We report accuracy for classification, mIoU for semantic segmentation, box and mask mean average precision (mAP$_{50:95}$) for detection and instance segmentation, and root mean square
error (RMSE) in mm for depth estimation. Models (SAM excluded) are scored by their mean rank over the datasets (Table~\ref{tab:main}). On the Jetson, we measure FPS on preprocessed frames after warm-up and compute energy per frame.

\begin{table}[t]
    \centering
    \caption{Cross-platform transfer between UAV and robot. mIoU (\%) of fine-tuned models on source (Own) and target test sets.}
    \label{tab:shift}
    \scriptsize
    \setlength{\tabcolsep}{3pt}\renewcommand{\arraystretch}{0.9}
    \sbox0{\adjustbox{max width=\columnwidth}{\let\sdpm\pm\renewcommand{\pm}{\color{black!45}\sdpm}%
\begin{tabular}{l*{5}{c}}
    \toprule
     & \multicolumn{3}{c}{Trained on {\color{pUav}\icuav}\,PhenoBench} & \multicolumn{2}{c}{Trained on {\color{pRob}\icrobot}\,WeedFrance} \\
    \cmidrule(lr){2-4}\cmidrule(lr){5-6}
     & Own & {\color{pRob}\icrobot}\,Sugar Beets & {\color{pRob}\icrobot}\,WeedFrance & Own & {\color{pUav}\icuav}\,PhenoBench \\
    \midrule
    \rowcolor{fnd!10}DINOv3 & 82.64$_{\pm0.12}$ & \textbf{67.06$_{\pm1.20}$} & \textbf{55.67$_{\pm0.52}$} & 82.69$_{\pm0.08}$ & 46.39$_{\pm2.05}$ \\
    \rowcolor{fnd!10}ConvNeXt & \textbf{84.74$_{\pm0.64}$} & 66.21$_{\pm3.21}$ & 52.54$_{\pm0.52}$ & \textbf{83.60$_{\pm0.38}$} & 47.90$_{\pm4.71}$ \\
    \rowcolor{agr!10}FoMo4Wheat & 81.87$_{\pm0.13}$ & 60.57$_{\pm3.46}$ & 53.49$_{\pm1.39}$ & 83.10$_{\pm0.06}$ & 56.72$_{\pm0.73}$ \\
    \rowcolor{agr!10}LeafVision & 79.16$_{\pm0.14}$ & 54.56$_{\pm2.02}$ & 52.63$_{\pm0.38}$ & 81.70$_{\pm0.06}$ & 55.33$_{\pm2.22}$ \\
    \rowcolor{agr!10}PlantSSL & 80.67$_{\pm0.07}$ & 61.38$_{\pm2.02}$ & 53.03$_{\pm0.59}$ & 82.80$_{\pm0.06}$ & 55.46$_{\pm1.25}$ \\
    \rowcolor{agr!10}AgriMAE & 81.36$_{\pm0.35}$ & 61.16$_{\pm0.60}$ & 53.62$_{\pm0.68}$ & 82.86$_{\pm0.08}$ & \textbf{59.00$_{\pm4.44}$} \\
    \rowcolor{agr!10}SPROUT & 83.33$_{\pm0.14}$ & 23.18$_{\pm1.79}$ & 53.13$_{\pm0.51}$ & 83.46$_{\pm0.52}$ & 56.49$_{\pm3.91}$ \\
    \bottomrule
\end{tabular}
}}%
    \global\shiftht=\dimexpr\ht0+\dp0\relax\usebox0%
\end{table}

\section{Experiments and Results}\label{sec:results}
\noindent\textbf{Frozen and fine-tuned performance.} General-purpose VFMs remain strong baselines for agricultural perception, with ConvNeXt and DINOv3 ranking among the top three in both setups (Table~\ref{tab:main}). FoMo4Wheat ranks fourth in both, while fine-tuning changes the rankings of other agricultural VFMs: SPROUT moves from ninth to third and PlantSSL drops from second to fifth. SPROUT leads on CropAndWeed and USU Corn, and ConvNeXt on depth estimation. \\

\noindent\textbf{Feature analysis.} We analyse features with PCA (Fig.~\ref{fig:pca}), $k$NN classification (Fig.~\ref{fig:knn}), and CKA between models (Fig.~\ref{fig:cka}, top) and before and after fine-tuning (Fig.~\ref{fig:cka}, bottom). PlantSSL has the highest $k$NN accuracy on DeepWeeds and CropAndWeed, and DINOv3 on CAWL, where differences are largest, while SPROUT ranks among the lowest on all three. In PCA, DINOv3, FoMo4Wheat, and PlantSSL separate plants from soil, as does ConvNeXt at a coarser resolution, while LeafVision, AgriMAE, and SPROUT produce noisy maps. FoMo4Wheat and LeafVision are the closest pair, and AgriMAE is closest to MAE on CAWL, while ConvNeXt and SPROUT, which differ most in architecture, are the least similar to the others. Fine-tuning mainly changes representations in the later transformer blocks and ConvNeXt's final stage. In SPROUT, all fine-tuned blocks are only weakly similar to the pretrained ones, indicating adaptation throughout the network. \\

\begin{table}[t]
    \centering
    \caption{Domain shift on RumexWeeds: fine-tuned box AP (\%). Unseen: the named farm, or Steng\r{a}rd in October, held out.}
    \label{tab:rumex}
    \scriptsize
    \setlength{\tabcolsep}{3pt}\renewcommand{\arraystretch}{0.9}%
    \sbox0{\let\sdpm\pm\renewcommand{\pm}{\color{black!45}\sdpm}%
\begin{tabular}{l*{4}{c}}
    \toprule
     & {\color{pRob}\icrobot}\,Same farms & \multicolumn{3}{c}{{\color{pRob}\icrobot}\,Unseen farm or season} \\
    \cmidrule(lr){2-2}\cmidrule(lr){3-5}
     & Random split & Lundholm & Stengård & Stengård, Oct. \\
    \midrule
    \rowcolor{fnd!10}DINOv3 & 23.34$_{\pm0.90}$ & \textbf{31.19$_{\pm3.21}$} & \textbf{13.23$_{\pm0.36}$} & 16.41$_{\pm0.45}$ \\
    \rowcolor{fnd!10}ConvNeXt & 20.62$_{\pm1.13}$ & 21.92$_{\pm2.54}$ & 10.63$_{\pm1.81}$ & 15.13$_{\pm1.26}$ \\
    \rowcolor{agr!10}FoMo4Wheat & 14.84$_{\pm0.41}$ & 20.05$_{\pm0.77}$ & 6.22$_{\pm1.06}$ & 10.27$_{\pm0.91}$ \\
    \rowcolor{agr!10}LeafVision & 10.31$_{\pm0.97}$ & 16.39$_{\pm1.35}$ & 4.76$_{\pm0.77}$ & 7.78$_{\pm0.57}$ \\
    \rowcolor{agr!10}PlantSSL & 13.93$_{\pm0.30}$ & 20.69$_{\pm1.46}$ & 6.12$_{\pm0.39}$ & 10.09$_{\pm0.58}$ \\
    \rowcolor{agr!10}AgriMAE & 19.51$_{\pm0.56}$ & 24.40$_{\pm0.76}$ & 9.98$_{\pm0.97}$ & 14.96$_{\pm0.82}$ \\
    \rowcolor{agr!10}SPROUT & \textbf{23.78$_{\pm0.90}$} & 25.25$_{\pm2.03}$ & 10.47$_{\pm0.71}$ & \textbf{16.90$_{\pm1.86}$} \\
    \bottomrule
\end{tabular}
}%
    \addtolength{\tabcolsep}{\dimexpr(\columnwidth*\number\dimexpr\ht0+\dp0\relax/\number\shiftht-\wd0)/10\relax}%
    \adjustbox{max width=\columnwidth, max totalheight=\shiftht}{\let\sdpm\pm\renewcommand{\pm}{\color{black!45}\sdpm}%
\begin{tabular}{l*{4}{c}}
    \toprule
     & {\color{pRob}\icrobot}\,Same farms & \multicolumn{3}{c}{{\color{pRob}\icrobot}\,Unseen farm or season} \\
    \cmidrule(lr){2-2}\cmidrule(lr){3-5}
     & Random split & Lundholm & Stengård & Stengård, Oct. \\
    \midrule
    \rowcolor{fnd!10}DINOv3 & 23.34$_{\pm0.90}$ & \textbf{31.19$_{\pm3.21}$} & \textbf{13.23$_{\pm0.36}$} & 16.41$_{\pm0.45}$ \\
    \rowcolor{fnd!10}ConvNeXt & 20.62$_{\pm1.13}$ & 21.92$_{\pm2.54}$ & 10.63$_{\pm1.81}$ & 15.13$_{\pm1.26}$ \\
    \rowcolor{agr!10}FoMo4Wheat & 14.84$_{\pm0.41}$ & 20.05$_{\pm0.77}$ & 6.22$_{\pm1.06}$ & 10.27$_{\pm0.91}$ \\
    \rowcolor{agr!10}LeafVision & 10.31$_{\pm0.97}$ & 16.39$_{\pm1.35}$ & 4.76$_{\pm0.77}$ & 7.78$_{\pm0.57}$ \\
    \rowcolor{agr!10}PlantSSL & 13.93$_{\pm0.30}$ & 20.69$_{\pm1.46}$ & 6.12$_{\pm0.39}$ & 10.09$_{\pm0.58}$ \\
    \rowcolor{agr!10}AgriMAE & 19.51$_{\pm0.56}$ & 24.40$_{\pm0.76}$ & 9.98$_{\pm0.97}$ & 14.96$_{\pm0.82}$ \\
    \rowcolor{agr!10}SPROUT & \textbf{23.78$_{\pm0.90}$} & 25.25$_{\pm2.03}$ & 10.47$_{\pm0.71}$ & \textbf{16.90$_{\pm1.86}$} \\
    \bottomrule
\end{tabular}
}%
\end{table}

\begin{figure}[!b]
    \centering
    \includegraphics[width=\columnwidth]{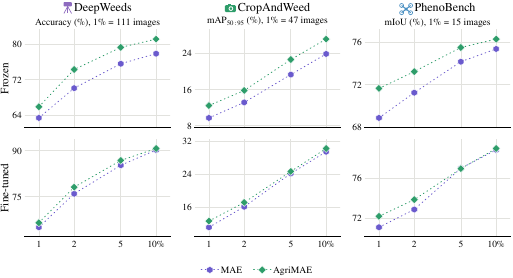}
    \caption{Label efficiency of AgriMAE and its base model MAE with 1 to 10\% of the training labels, frozen (top) and fine-tuned (bottom), with the datasets, metrics, and subsets of Fig.~\ref{fig:labels}.}
    \label{fig:labelsmae}
\end{figure}

\begin{figure*}[t]
    \centering
    \includegraphics[width=\textwidth]{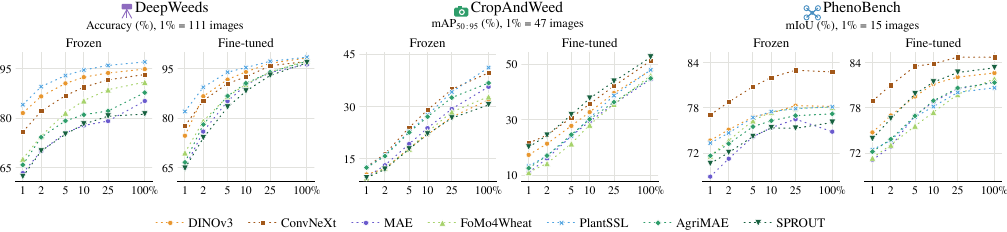}
    \caption{Label efficiency (log scale), frozen (left) and fine-tuned (right) per dataset. Nested subsets per seed, shared by all models.}
    \label{fig:labels}
\end{figure*}

\noindent\textbf{Label efficiency.} Differences between fine-tuned models grow as the number of labels decreases (Fig.~\ref{fig:labels}). The tested field-pretrained models show no consistent advantage in label efficiency. MAE, FoMo4Wheat, AgriMAE, and SPROUT fall behind on DeepWeeds with the fewest labels. PlantSSL on DeepWeeds and ConvNeXt on PhenoBench lead both frozen and fine-tuned. With frozen features, AgriMAE stays above MAE at every label budget (Fig.~\ref{fig:labelsmae}). After fine-tuning, it remains ahead with the fewest labels, e.g., 111 DeepWeeds, 47 CropAndWeed, and 15 PhenoBench images, and the two converge as labels increase. The advantage of AgriMAE is thus largest when labels are scarcest. \\

\begin{table*}[t]
    \centering
    \caption{Continual pretraining on field images. Bold: best per model.}
    \label{tab:cpt}
    \scriptsize
    \setlength{\tabcolsep}{4pt}\renewcommand{\arraystretch}{1.145}%
    \setlength{\aboverulesep}{0pt}\setlength{\belowrulesep}{0pt}%
    \sbox0{\let\sdpm\pm\renewcommand{\pm}{\color{black!45}\sdpm}%
\begin{tabular}{cl*{8}{c}}
    \toprule
     & & {\tiny acc.\,$\uparrow$}\,\taskC & \multicolumn{2}{c}{{\tiny mIoU\,$\uparrow$}\,\taskS} & \multicolumn{3}{c}{{\tiny mAP\textsubscript{\fontsize{4pt}{4pt}\selectfont 50:95}\,$\uparrow$}\,\taskD} & {\tiny mask mAP\textsubscript{\fontsize{4pt}{4pt}\selectfont 50:95}\,$\uparrow$}\,\taskI & {\tiny RMSE (mm)\,$\downarrow$}\,\taskZ \\
    \cmidrule(lr){3-3}\cmidrule(lr){4-5}\cmidrule(lr){6-8}\cmidrule(lr){9-9}\cmidrule(lr){10-10}
     & & {\color{pGnd}\icground}\,DeepWeeds & {\color{pUav}\icuav}\,PhenoBench & {\color{pRob}\icrobot}\,WeedFrance & {\color{pHand}\ichand}\,CropAndWeed & {\color{pHand}\ichand}\kern1pt{\color{pRob}\icrobot}\,Horseradish & {\color{pUav}\icuav}\,USU Corn & {\color{pHand}\ichand}\,CAWL & {\color{pRob}\icrobot}\,Sugar Beets \\
    \midrule
    \rowcolor{fnd!10}\cellcolor{white} & DINOv3 & 94.91$_{\pm0.18}$ & \textbf{78.20$_{\pm0.31}$} & 81.46$_{\pm0.35}$ & 31.90$_{\pm0.16}$ & 73.08$_{\pm0.86}$ & 33.20$_{\pm1.65}$ & \textbf{50.72$_{\pm1.13}$} & 16.78$_{\pm0.12}$ \\
    \rowcolor{agr!10}\cellcolor{white} & \quad + AdaptFormer & 94.73$_{\pm0.16}$ & 77.48$_{\pm0.66}$ & \textbf{81.47$_{\pm0.28}$} & 31.51$_{\pm0.04}$ & \textbf{73.48$_{\pm0.70}$} & 32.96$_{\pm0.18}$ & 49.73$_{\pm0.20}$ & 16.74$_{\pm0.04}$ \\
    \rowcolor{agr!10}\cellcolor{white} & \quad + ExPLoRA & 95.32$_{\pm0.30}$ & 77.94$_{\pm0.06}$ & 81.29$_{\pm0.39}$ & 31.82$_{\pm0.12}$ & 73.20$_{\pm0.29}$ & \textbf{33.47$_{\pm0.50}$} & 50.52$_{\pm0.78}$ & 16.72$_{\pm0.09}$ \\
    \rowcolor{agr!10}\cellcolor{white} & \quad + DIET-CP & \textbf{95.58$_{\pm0.33}$} & 77.14$_{\pm0.95}$ & 81.24$_{\pm0.42}$ & \textbf{32.89$_{\pm0.13}$} & 73.40$_{\pm0.31}$ & 33.00$_{\pm2.46}$ & 50.10$_{\pm0.39}$ & \textbf{16.70$_{\pm0.09}$} \\
    \cmidrule(lr){2-10}
    \rowcolor{inet!10}\cellcolor{white} & MAE & 85.26$_{\pm0.38}$ & 74.83$_{\pm2.14}$ & 80.38$_{\pm0.36}$ & 35.64$_{\pm0.16}$ & \textbf{74.24$_{\pm0.21}$} & 36.27$_{\pm0.49}$ & 25.90$_{\pm0.94}$ & 17.24$_{\pm0.07}$ \\
    \rowcolor{agr!10}\cellcolor{white}\multirow{-6}{*}{\rotatebox{90}{\tiny\textsc{Frozen}}} & \quad AgriMAE & \textbf{87.80$_{\pm0.74}$} & \textbf{77.20$_{\pm0.14}$} & \textbf{80.68$_{\pm0.12}$} & \textbf{36.73$_{\pm0.21}$} & 74.06$_{\pm0.61}$ & \textbf{37.34$_{\pm1.17}$} & \textbf{26.31$_{\pm0.87}$} & \textbf{17.06$_{\pm0.10}$} \\
    \midrule
    \rowcolor{fnd!10}\cellcolor{white} & DINOv3 & 98.31$_{\pm0.41}$ & \textbf{82.64$_{\pm0.12}$} & 82.69$_{\pm0.08}$ & \textbf{47.84$_{\pm0.09}$} & 79.08$_{\pm0.56}$ & 37.05$_{\pm0.37}$ & 50.88$_{\pm0.61}$ & 16.06$_{\pm0.02}$ \\
    \rowcolor{agr!10}\cellcolor{white} & \quad + AdaptFormer & \textbf{98.40$_{\pm0.23}$} & 81.12$_{\pm0.03}$ & 82.66$_{\pm0.15}$ & 47.47$_{\pm0.08}$ & 79.41$_{\pm0.29}$ & 36.54$_{\pm0.44}$ & \textbf{51.89$_{\pm0.66}$} & 16.06$_{\pm0.02}$ \\
    \rowcolor{agr!10}\cellcolor{white} & \quad + ExPLoRA & 98.37$_{\pm0.03}$ & 80.97$_{\pm0.07}$ & \textbf{82.93$_{\pm0.21}$} & 47.56$_{\pm0.29}$ & 79.60$_{\pm0.36}$ & 36.21$_{\pm0.56}$ & 50.06$_{\pm1.31}$ & 16.07$_{\pm0.09}$ \\
    \rowcolor{agr!10}\cellcolor{white} & \quad + DIET-CP & 98.12$_{\pm0.31}$ & 81.08$_{\pm0.02}$ & 82.09$_{\pm0.60}$ & 47.51$_{\pm0.34}$ & \textbf{79.74$_{\pm0.67}$} & \textbf{38.18$_{\pm0.26}$} & 51.50$_{\pm0.05}$ & \textbf{16.04$_{\pm0.02}$} \\
    \cmidrule(lr){2-10}
    \rowcolor{inet!10}\cellcolor{white} & MAE & 96.34$_{\pm0.76}$ & \textbf{81.47$_{\pm0.07}$} & \textbf{82.91$_{\pm0.07}$} & 44.58$_{\pm0.27}$ & \textbf{78.56$_{\pm0.82}$} & 35.66$_{\pm0.26}$ & \textbf{38.81$_{\pm0.70}$} & 16.57$_{\pm0.14}$ \\
    \rowcolor{agr!10}\cellcolor{white}\multirow{-6}{*}{\rotatebox{90}{\tiny\textsc{Fine-tuned}}} & \quad AgriMAE & \textbf{97.30$_{\pm0.30}$} & 81.36$_{\pm0.35}$ & 82.86$_{\pm0.08}$ & \textbf{44.92$_{\pm0.05}$} & 78.48$_{\pm0.74}$ & \textbf{36.91$_{\pm0.84}$} & 38.40$_{\pm2.97}$ & \textbf{16.42$_{\pm0.03}$} \\
    \bottomrule
\end{tabular}
}%
    \ifdim\wd0<\textwidth\addtolength{\tabcolsep}{\dimexpr(\textwidth-\wd0)/20\relax}\fi
    \adjustbox{max width=\textwidth}{}
\end{table*}

\begin{figure*}[t]
    \centering
    \includegraphics[scale=0.95]{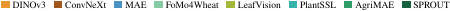}\\[3pt]
    \includegraphics[height=3cm]{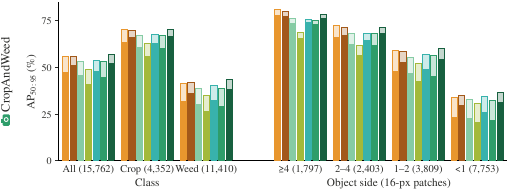}\hfill
    \vrule width 0.4pt\hfill
    \includegraphics[height=3cm]{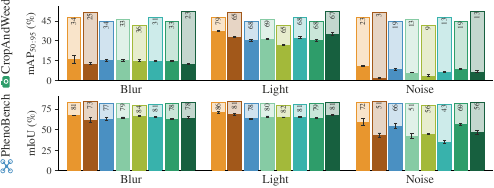}
    \caption{Left: CropAndWeed AP per class and size at 512/1024\,px (solid/faded; FoMo4Wheat 518/1036), with object counts. Right: clean (faded) and corrupted (solid) scores, averaged over five severities and two corruptions per group. Whiskers: standard deviation over three seeds. Numbers: \% of clean score kept.}
    \label{fig:sizerob}
\end{figure*}

\begin{figure*}[t]
    \centering
    \includegraphics[width=\textwidth]{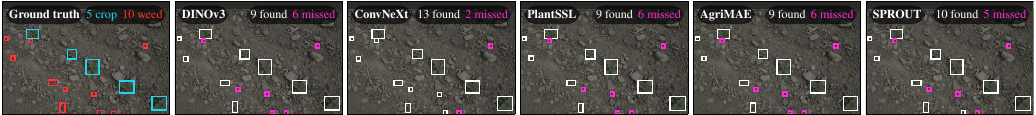}
    \caption{Detections by the fine-tuned models on a CropAndWeed test image. Crop: cyan, weed: red, found: white, and missed: magenta.}
    \label{fig:dets}
\end{figure*}

\noindent\textbf{Small-plant detection.} Fig.~\ref{fig:sizerob} (left) shows AP by class and object size. Objects smaller than one patch make up half of the test instances and show the largest differences. SPROUT and ConvNeXt are ahead on these, and DINOv3 on those covering four or more patches. All models detect weeds less accurately than crops. Doubling the input resolution improves DINOv3, AgriMAE, and FoMo4Wheat by 7--8 points, compared with about 5 for SPROUT and ConvNeXt, and DINOv3 then performs as well as ConvNeXt. In Fig.~\ref{fig:dets}, all models detect every crop but miss some small weeds, and ConvNeXt misses the fewest. The relative strengths of the backbones thus vary with plant size and input resolution. \\

\noindent\textbf{Robustness.} Fig.~\ref{fig:sizerob} (right) shows the corruption results of the fine-tuned models. Noise is most harmful and lighting least, with larger relative performance drops on CropAndWeed than on PhenoBench. DINOv3 is the most stable overall, while ConvNeXt and SPROUT, despite higher clean scores, are among the most affected. High clean-image accuracy does not necessarily imply robustness to corruption. \\

\begin{table}[t]
    \centering
    \caption{Tests of the convolutional layers in SPROUT and DINOv3.}
    \label{tab:stem}
    \scriptsize
    \setlength{\tabcolsep}{2.2pt}\renewcommand{\arraystretch}{1.0}
    \adjustbox{max width=\columnwidth}{\let\sdpm\pm
\renewcommand{\pm}{\color{black!45}\sdpm}%
\begin{tabular}{l*{3}{c}*{2}{c}*{3}{c}}
    \toprule
     & \multicolumn{3}{c}{Input layers} & \multicolumn{2}{c}{Transformer}
     & \multicolumn{2}{c}{{\tiny mAP$_{50:95}$\,$\uparrow$}\,\taskD}
     & {\tiny mIoU\,$\uparrow$}\,\taskS \\
    \cmidrule(lr){2-4}\cmidrule(lr){5-6}\cmidrule(lr){7-8}\cmidrule(lr){9-9}
     & Type & Weights & Training & Weights & Training & {\color{pHand}\ichand}\,CropAndWeed & {\color{pUav}\icuav}\,USU Corn & {\color{pUav}\icuav}\,PhenoBench \\
    \midrule
    \rowcolor{agr!10}
    \textbf{SPROUT} & conv. & pretrained & {\color{green!50!black}$\checkmark$} & pretrained & {\color{green!50!black}$\checkmark$}
    & 52.53$_{\pm0.20}$ & 42.11$_{\pm0.35}$ & \textbf{83.33$_{\pm0.14}$} \\
     & conv. & pretrained & {\color{red!80!black}$\times$} & pretrained & {\color{green!50!black}$\checkmark$}
    & 38.02$_{\pm0.30}$ & 34.97$_{\pm0.06}$ & 79.32$_{\pm0.22}$ \\
     & conv. & pretrained & {\color{green!50!black}$\checkmark$} & pretrained & {\color{red!80!black}$\times$}
    & \textbf{52.78$_{\pm0.10}$} & 42.37$_{\pm0.32}$ & 83.02$_{\pm0.22}$ \\
     & conv. & random & {\color{green!50!black}$\checkmark$} & pretrained & {\color{green!50!black}$\checkmark$}
    & 51.72$_{\pm0.22}$ & 41.93$_{\pm0.65}$ & 82.34$_{\pm0.07}$ \\
     & conv. & pretrained & {\color{green!50!black}$\checkmark$} & random & {\color{green!50!black}$\checkmark$}
    & 52.66$_{\pm0.24}$ & \textbf{42.84$_{\pm0.49}$} & 82.99$_{\pm0.50}$ \\
     & conv. & random & {\color{green!50!black}$\checkmark$} & random & {\color{green!50!black}$\checkmark$}
    & 51.96$_{\pm0.10}$ & 41.21$_{\pm0.36}$ & 82.34$_{\pm0.19}$ \\
    \midrule
    \rowcolor{fnd!10}
    \textbf{DINOv3} & patch & pretrained & {\color{green!50!black}$\checkmark$} & pretrained & {\color{green!50!black}$\checkmark$}
    & 47.84$_{\pm0.09}$ & 37.05$_{\pm0.37}$ & 82.64$_{\pm0.12}$ \\
     & conv. & random & {\color{green!50!black}$\checkmark$} & pretrained & {\color{green!50!black}$\checkmark$}
    & 52.17$_{\pm0.39}$ & 38.48$_{\pm0.25}$ & 81.94$_{\pm0.03}$ \\
    \bottomrule
\end{tabular}
}
\end{table}

\noindent\textbf{Domain shift.} Table~\ref{tab:shift} shows the cross-platform results. All models degrade substantially. DINOv3 transfers well to both robot datasets but, like ConvNeXt, worse to PhenoBench, where AgriMAE transfers better, although it was pretrained on unlabelled PhenoBench images. Despite strong source-domain performance, SPROUT drops to 23.18\% mIoU on Sugar Beets, showing the limitations of in-distribution rankings under domain shift. On the held-out RumexWeeds splits (Table~\ref{tab:rumex}), DINOv3 is ahead or comparable, while ConvNeXt is below SPROUT and AgriMAE on Lundholm. No single backbone consistently leads across the tested domain shifts. \\

\noindent\textbf{Role of the convolutional layers.} SPROUT differs from the general-purpose VFMs in architecture and pretraining (Table~\ref{tab:stem}). Freezing its convolutional layers lowers performance, whereas freezing the transformer has little effect. Training from scratch costs under one point per task. With SPROUT's randomly initialised convolutional stem at the same 16\,px stride, DINOv3 approaches SPROUT on CropAndWeed but not on PhenoBench, suggesting that the potential of hybrid CNN--ViT architectures is task-dependent. \\

\noindent\textbf{Continual pretraining.} The tested methods bring small, dataset-dependent gains to DINOv3 (Table~\ref{tab:cpt}): at least one improves on six of eight datasets in both settings, while all slightly reduce performance on PhenoBench. Starting from MAE, continual pretraining is more effective: AgriMAE improves on seven of eight datasets when frozen and on four after fine-tuning, gaining most with few labels (Fig.~\ref{fig:labelsmae}). \\

\begin{figure*}[t]
    \centering
    \includegraphics[width=\textwidth]{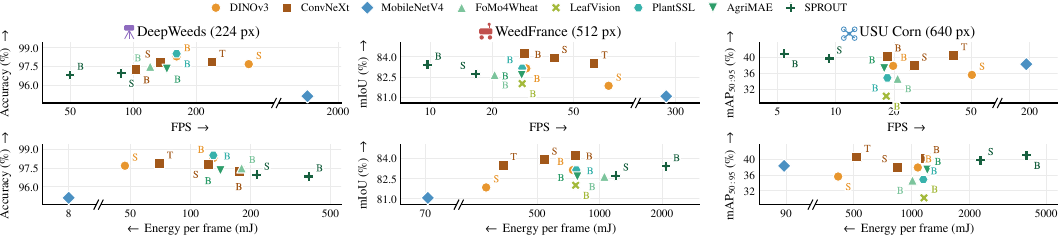}
    \caption{Accuracy--efficiency trade-offs of the fine-tuned models on an NVIDIA Jetson Orin Nano. FPS (top) and energy per frame (bottom), log scale. Arrows: better direction. Letters: model size (Tiny (T), Small (S), and Base (B)). Input size next to each dataset (FoMo4Wheat: 518\,px on WeedFrance and USU Corn).}
    \label{fig:deploy}
\end{figure*}

\noindent\textbf{Embedded inference.} Among the tested backbones, ConvNeXt-T offers a favourable accuracy--efficiency trade-off (Fig.~\ref{fig:deploy}). It is within one point of ConvNeXt-B and of the most accurate model on all three datasets and runs at 238, 63, and 41\,FPS on DeepWeeds, WeedFrance, and USU Corn, respectively. On USU Corn, SPROUT-B is the most accurate but runs at 5\,FPS with about eight times the energy per frame of ConvNeXt-T, and on all three datasets SPROUT-S, with about a quarter of DINOv3-B's parameters, is slower than \mbox{DINOv3-B}. \mbox{MobileNetV4} is the fastest and most energy-efficient and matches DINOv3-B on USU Corn but is the least accurate on DeepWeeds and WeedFrance.

\section{Discussion}\label{sec:discussion}
\noindent\textbf{Finding 1: Species classification is a weak proxy for weed and crop detection.} Robot perception relies on dense tasks such as weed detection and crop segmentation, whereas VFMs are often compared by classification on global features. Reconstruction and denoising may preserve local structure without producing well-separated classes. MAE, AgriMAE, and SPROUT have among the lowest $k$NN accuracies (Fig.~\ref{fig:knn}), yet outperform DINOv3 in frozen detection on several datasets (Table~\ref{tab:main}). PlantSSL leads in both on CropAndWeed, so the two properties are not mutually exclusive. The supervised ViT's global objective may not preserve the spatial detail needed to localise small plants. Despite additional dense-feature objectives, SigLIP 2 ranks near it on frozen detection, suggesting a possible influence of its image--text objective. Models pretrained on the same data can also learn different representations: in CKA, ConvNeXt is about as similar to its teacher DINOv3 as an ImageNet-supervised ViT is (Fig.~\ref{fig:cka}, top). PlantSSL, pretrained on many plant species, has stronger frozen features than FoMo4Wheat, pretrained on images of a single crop. Despite differences in curation and recipe, the results are consistent with a benefit from species diversity. LeafVision's weaker performance may reflect its pretraining on leaf close-ups rather than whole-plant images. Our comparison assesses released backbones with their respective feature interfaces rather than isolating individual pretraining choices. \\

\noindent\textbf{Finding 2: Agricultural backbones rank differently when frozen and fine-tuned.} Frozen evaluation is a cheap way to select a backbone, but robots often deploy fine-tuned models. The two evaluations can rank models differently~\cite{kerssies2024}, as they measure the utility of pretrained features and the quality of the weights as an initialisation. AgriMAE and SPROUT have noisy maps (Fig.~\ref{fig:pca}) yet score well on frozen detection, indicating that a head can decode structure PCA does not show. Fine-tuning changes all of SPROUT's blocks (Fig.~\ref{fig:cka}), while PlantSSL's features, learned from object-centric images, separate plant species well but gain modestly from fine-tuning. DINOv3 and ConvNeXt are strong in both, and fine-tuning changes their later layers (Fig.~\ref{fig:cka}), consistent with findings in medical imaging~\cite{huix2024}. Similarly, a recent study finds that fine-tuning changes Earth observation models more than DINOv3, even on Earth observation data~\cite{turkoglu2026}. \\

\noindent\textbf{Finding 3: Convolutional layers help detect small plants.} Robots often need to detect crops and weeds at early growth stages, when they cover only a few pixels in the image. Patch size may limit ViT localisation of small plants (Fig.~\ref{fig:sizerob}). A randomly initialised convolutional stem at the same stride improves DINOv3 on CropAndWeed without requiring pretrained stem weights (Table~\ref{tab:stem}). ConvNeXt and SPROUT keep higher-resolution feature maps in their convolutional layers, which is consistent with their lead on these plants and ConvNeXt's lead on depth estimation, while DINOv3 performs best once plants cover several patches. Higher input resolution reduces the relative patch size, with larger gains for the tested patch-based ViTs. \\

\noindent\textbf{Finding 4: Accuracy on one field does not predict robustness or transfer to new fields.} Field robots operate across farms, seasons, and lighting conditions, and their images are affected by blur and sensor noise. ConvNeXt and SPROUT may rely on fine spatial detail that blur and noise degrade, whereas ViTs aggregate each patch into one token. ConvNeXt is distilled from DINOv3 on the same data yet is among the most affected, while the agricultural ViTs tokenise the same way and are also less robust. Robustness rankings are not explained by tokenisation or pretraining data alone. Synthetic corruptions provide controlled tests but do not capture the variability of natural field conditions. Cross-platform transfer involves compound shifts in scale, viewpoint, camera, illumination, and sometimes crop type (Table~\ref{tab:shift}). DINOv3 leads from UAV to robot images, while both general-purpose models rank below the agricultural ones in reverse. On RumexWeeds, it leads on both held-out farms and remains competitive on the held-out season. \\

\noindent\textbf{Finding 5: Field adaptation gains depend on the starting model.} Robots can collect unlabelled images of a new field at little cost, whereas labels remain scarce, so adapting a backbone to field images without labels is attractive. In our setting, it has little effect on DINOv3, possibly due to its large-scale pretraining on 1.7\,B images, which also limits weight changes under fine-tuning~\cite{turkoglu2026}, the limited adaptation capacity of the tested methods, and the modest amount of adaptation data. For a weaker starting model, field pretraining appears more beneficial: AgriMAE~\cite{agrimae}, continually pretrained on field images by reconstructing DINOv3 teacher features, improves on the ImageNet-pretrained MAE, most clearly with frozen features and with few labels (Fig.~\ref{fig:labelsmae}).

\section{Recommendations and Conclusion}\label{sec:conclusion}
\noindent\textbf{Practical suggestions.} Our results suggest five guidelines for agricultural robots. (i) Start from a general-purpose model, e.g., ConvNeXt, which has the best in-distribution mean rank, both frozen and fine-tuned. (ii) Consider PlantSSL for plant-species classification and SPROUT for fine-tuned small-plant detection. (iii) On embedded hardware, prioritise measured inference speed over parameter count; on the Jetson Orin Nano, ConvNeXt-T gives a favourable accuracy--efficiency trade-off among the tested backbones. (iv) With few labels, prioritise frozen performance on the target task over the pretraining domain alone. (v) Evaluate fine-tuned models on held-out fields, seasons, or platforms, where in-distribution rankings can change. \\

\noindent\textbf{Future directions.} Agricultural VFMs are at an early stage, and developing domain-specific models is worthwhile. A key direction is large-scale, in-field pretraining data. Such datasets exist~\cite{sprout,benito2025} but are rarely public~\cite{benito2025,agrifmplus}, so open datasets and public weights are needed, and agriculture-specific augmentations could improve pretraining~\cite{moummad2026}. Agricultural VFMs could also be assessed by how much of their representation fine-tuning reuses~\cite{turkoglu2026}. Efficiency-oriented directions include distilling general-purpose or agricultural VFMs into compact students, exploring hybrid \mbox{CNN--ViT} architectures, and developing data-efficient continual pretraining on field images. In the longer term, embodied agricultural foundation models are a promising research direction. \\

\noindent\textbf{Conclusion.} We presented \emph{AgriVFMBench}, a benchmark of VFMs for agricultural robots. General-purpose VFMs rank best overall, while ConvNeXt-T offers a favourable accuracy--efficiency trade-off on embedded hardware. We release the code to reproduce our results and hope AgriVFMBench will help future research on agricultural VFMs.

{
    \bibliographystyle{ieeenat_fullname}
    \bibliography{references}
}

\end{document}